\documentclass[conference]{IEEEtran}
\IEEEoverridecommandlockouts

\usepackage{cite}
\usepackage{amsmath,amssymb,amsfonts}
\usepackage{algorithmic}
\usepackage{graphicx}
\usepackage{textcomp}
\usepackage{xcolor}

\usepackage{marvosym}

\def\BibTeX{{\rm B\kern-.05em{\sc i\kern-.025em b}\kern-.08em
    T\kern-.1667em\lower.7ex\hbox{E}\kern-.125emX}}

\begin{document}

\title{\LARGE \bf
SCProtoNet: Spatial and Channel Reconstruction Prototype Network for Real Time instance Segmentation
}

\author{Zhou Fang$^{1}$$^{*}$, Hai Huang$^{1}$ $^{*}$ \textsuperscript{\Letter}, Hong Chen$^{2}$, Shan Yue$^{1}$, Zhenqi Tang$^{1}$
\thanks{This work was supported by the National Key R\&D Program of China under Grant 2022YFF0904300.}
\thanks{$^{1}$ Zhou Fang, Hai Huang, Shan Yue and Zhenqi Tang are with the School of Information and Communication Engineering, Beijing University of Posts and Telecommunications, Beijing, China.}
\thanks{$^{2}$ Hong Chen is with the School of Computer Science, Beijing University of Posts and Telecommunications and Key Laboratory of Interactivate Technology and Experience System, Ministry of Culture and Tourism, Beijing, China.}
\thanks{$^{*}$ Equal Contribution: zhoufang1@bupt.edu.cn}%
\thanks{\textsuperscript{\Letter}  Corresponding Author: huanghai@bupt.edu.cn}%
}

\maketitle
\AddToHookNext{shipout/foreground}{%
  \put(42,-746){\parbox[t]{528pt}{\fontsize{7.5}{8.5}\selectfont
    \textcopyright\ 2025 IEEE. Personal use of this material is permitted. Permission from IEEE must be obtained for all other uses, in any current or future media, including reprinting/republishing this material for advertising or promotional purposes, creating new collective works, for resale or redistribution to servers or lists, or reuse of any copyrighted component of this work in other works.\\
    Z. Fang, H. Huang, H. Chen, S. Yue, and Z. Tang, \lq\lq SCProtoNet: Spatial and Channel Reconstruction Prototype Network for Real Time instance Segmentation,\rq\rq\
    \textit{2025 International Joint Conference on Neural Networks (IJCNN)}, Rome, Italy, 2025, pp. 1--8. DOI: \pdfstartlink attr {/Border [0 0 0]} user {/Subtype /Link /A << /S /URI /URI (https://ieeexplore.ieee.org/document/11228872) >>}10.1109/IJCNN64981.2025.11228872\pdfendlink.}}%
}

\begin{abstract}
    Instance segmentation is a critical computer vision task for applications ranging from autonomous driving to medical imaging, but existing methods struggle to balance high-quality segmentation with real-time performance. While transformer-based approaches achieve state-of-the-art accuracy, they are computationally prohibitive for real-time applications, and lightweight alternatives often sacrifice precision on complex scenes. We propose SCProtoNet, a novel instance segmentation framework that achieves both high accuracy and real-time inference speed. Our key innovations are: (1) a Spatial and Channel Reconstruction Prototype Generation module that dynamically refines feature representations by integrating spatial and channel attention mechanisms, significantly improving boundary precision; and (2) a Simplified Bi-directional Feature Fusion module that adaptively balances semantic information with spatial details, enhancing multi-scale representation with minimal computational overhead. SCProtoNet leverages a Swin Transformer Tiny backbone with shifted window attention to efficiently capture hierarchical features without the quadratic complexity of standard transformers. Extensive experiments demonstrate that SCProtoNet achieves 32.3 Mask AP on COCO at 35.2 FPS, outperforming existing real-time methods by 2.5\% in accuracy while maintaining higher inference speed. Further evaluations on Cityscapes, LVIS, and ADE20K confirm our method's strong generalization capabilities across diverse domains, establishing a new efficiency-accuracy paradigm for real-time instance segmentation.
\end{abstract}


\section{Introduction}
Instance segmentation, which aims to simultaneously detect and delineate object instances within an image \cite{kirillov2019, hekaiming2017}, is fundamental to numerous applications including autonomous driving \cite{gui2024, Lanesegnet}, augmented reality \cite{gu2024}, medical imaging \cite{sun2023}, and robotics \cite{kimhi2025}. Despite significant advances, current methods face a critical trade-off between segmentation quality and computational efficiency. State-of-the-art transformer-based approaches like MaskFormer \cite{maskformer2021} and MaskDINO \cite{maskdino2023} achieve impressive accuracy but are prohibitively expensive for real-time applications. Conversely, lightweight models such as YOLACT \cite{yolact} and CondInst \cite{condinst} prioritize speed at the cost of reduced precision, particularly struggling with small objects and occlusions. 

A key challenge in real-time instance segmentation is effectively modeling multi-scale features while maintaining computational efficiency. Convolutional neural networks (CNNs) are limited by their local receptive fields \cite{maur2023}, while vision transformers (ViTs) achieve global context but introduce quadratic complexity \cite{vit2010}. Recent hierarchical approaches \cite{li2024, wang2023} have improved the speed-accuracy trade-off, but still face limitations in dynamic scene adaptation. Existing feature fusion strategies like Feature Pyramid Networks (FPNs) \cite{fpn2017} and Path Aggregation Networks (PANet) \cite{panet2018} employ static fusion mechanisms that fail to adapt to varying scene complexities, resulting in suboptimal performance in real-world environments. 

To address these limitations, we propose SCProtoNet, a novel real-time instance segmentation framework with two key innovations: (1) Spatial and Channel Reconstruction Prototype Generation (SCRPG), which dynamically refines instance representations through efficient attention mechanisms, and (2) Simplified Bi-directional Feature Fusion (Sim-BFF), which adaptively balances semantic and spatial information across scales with minimal computational overhead. Unlike previous approaches that use fixed fusion weights, Sim-BFF dynamically adjusts feature importance based on scene complexity, significantly improving segmentation quality in challenging scenarios. 

SCProtoNet is further enhanced by its use of the Swin Transformer Tiny backbone \cite{swintiny}, which efficiently captures both local and global feature dependencies while reducing memory and computational costs. Unlike standard transformers that apply global self-attention to the entire image, Swin-Tiny partitions feature maps into local non-overlapping windows, shifting them across layers to progressively expand the receptive field. This design enables SCProtoNet to achieve a superior trade-off between segmentation accuracy and inference speed, making it well-suited for real-time applications in resource-constrained environments.

Extensive experiments on the COCO dataset demonstrate that SCProtoNet achieves a Mask AP of 32.3 and an inference speed of 35.2 FPS, surpassing previous real-time models in both accuracy and efficiency. Further evaluations on Cityscapes, LVIS, and ADE20K confirm its robustness across diverse datasets, highlighting its adaptability to complex environments. The proposed framework sets a new benchmark for real-time instance segmentation, bridging the gap between high-performance segmentation models and practical deployment in real-world applications.

\section{RELATED WORK}

\subsection{Prototype Generation}
Prototype Generation Networks have emerged as a promising approach to reducing redundancy and improving computational efficiency in instance segmentation \cite{zhu2019semantic}. YOLACT \cite{yolact} extended this concept by generating a set of global prototypes and linearly combining them with instance-specific features, enabling real-time instance segmentation.YOLACT++ \cite{yolact++} enhanced this with deformable convolutions and feature fusion optimizations , while YolactEdge \cite{yolactedge} streamlined inference for edge devices, achieving 0.9 FPS gains over YOLACT. BlendMask \cite{blendmask} and CondInst \cite{condinst} further refined this approach by integrating prototype learning with anchor-free and dynamic weight generation mechanisms, achieving improved segmentation quality while maintaining competitive inference speed. However, these models often struggle with feature redundancy and suboptimal representation, particularly in complex occlusion scenarios. 

Attention mechanisms have been widely explored to enhance prototype-based feature refinement. SE-Net \cite{senet} and SKNet \cite{sknet} introduced channel attention to adaptively recalibrate feature responses, improving instance segmentation accuracy. Despite their effectiveness, these models involve computationally expensive operations, limiting real-time deployment. SCProtoNet builds on these foundations by introducing the \textbf{SCRPG} module, which dynamically refines feature maps through spatial and channel attention mechanisms. Additionally, the incorporation of a dynamic sampling mechanism enables efficient adaptation to varying object sizes, directly addressing the shortcomings of existing prototype-based segmentation methods in real-time scenarios.

\subsection{Feature Fusion}
Feature fusion plays a critical role in multi-scale representation learning for instance segmentation. The Feature Pyramid Network (FPN) \cite{fpn2017} introduced a top-down pathway to integrate multi-scale features, significantly improving object detection and segmentation. However, its rigid structure limits adaptability in complex scenarios. PANet \cite{panet2018} extended this by introducing bottom-up pathways for deeper multi-level feature interactions, improving segmentation precision. Neural Architecture Search for FPNs (NAS-FPN) \cite{nasfpn} further optimized feature pyramid architectures using automated search strategies, achieving state-of-the-art results in object detection. More recently, BiFPN \cite{efficientdet} introduced bidirectional feature integration to balance accuracy and computational efficiency.

Despite these improvements, conventional feature fusion strategies suffer from computational redundancy and fixed fusion mechanisms. SCProtoNet addresses these challenges through the \textbf{Sim-BFF} module, which enhances multi-scale feature aggregation while maintaining computational efficiency. Unlike PANet and BiFPN, Sim-BFF employs a lightweight adaptive weighting mechanism, allowing dynamic adjustment of feature importance across scales. This enables better preservation of fine-grained spatial details while minimizing the computational cost, making it particularly effective for real-time applications.

\subsection{Instance Segmentation with Transformers}
The introduction of Transformer-based architectures has further revolutionized instance segmentation by enabling global feature modeling through self-attention mechanisms. Vision Transformer \cite{vit2010} and DETR families \cite{detr, vistr, fastinst} pioneered the use of self-attention for object detection and segmentation, demonstrating the potential of transformers in end-to-end instance segmentation. However, these approaches suffer from high computational complexity, making them impractical for real-time deployment. MaskFormer \cite{maskformer2021} and Max-DeepLab \cite{maxdeeplab} improved upon these methods by leveraging hierarchical attention mechanisms, but their high resource demands still pose challenges for real-time applications.

Swin Transformer \cite{swintiny} mitigated these issues by introducing hierarchical vision transformers with shifted windows, significantly reducing computational complexity while maintaining strong segmentation performance. SCProtoNet builds upon these advancements by leveraging \textbf{Swin Transformer Tiny} as a lightweight backbone that retains hierarchical feature extraction capabilities while reducing memory overhead. By incorporating Swin-Tiny, SCProtoNet effectively bridges the gap between accuracy and efficiency in real-time instance segmentation, offering state-of-the-art performance while maintaining practical inference speed.
\begin{figure*}[ht]
        \centering
        \includegraphics[width=0.8\textwidth,trim=10 20 10 10,clip]{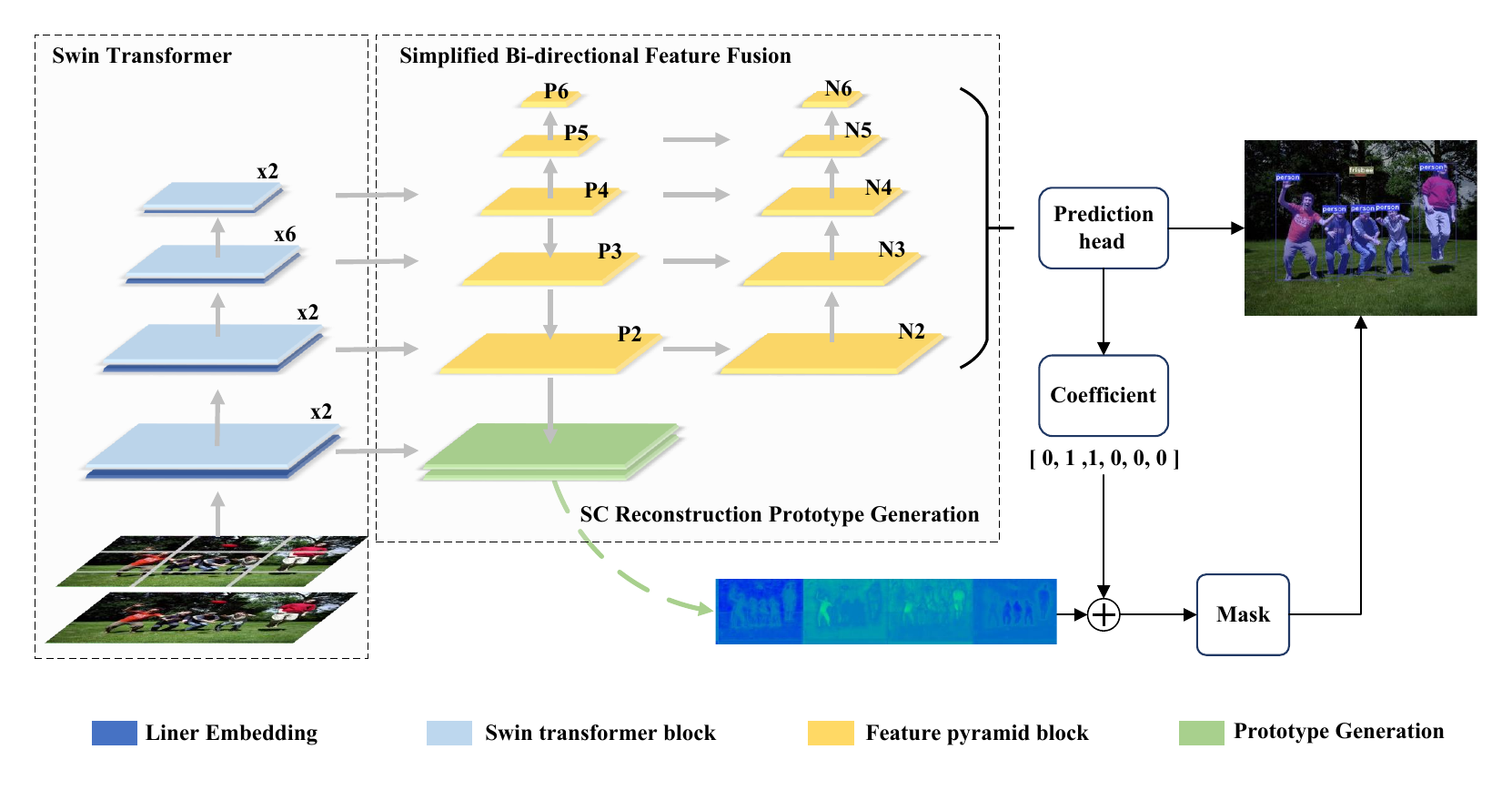}
        \caption{The architecture of SCProtoNet, illustrating the Swin Transformer Tiny backbone, Simplified Bidirectional Feature Fusion module, and the Spatial and Channel Reconstruction Prototype Generation module. $P6$ to $P2$ describe the top-down simplified feature pyramid, and $N2$ to $N6$ describe the bottom-up feature fusion module. The final instance's class, bounding box, and coefficients are produced by the Prediction Head, and the final instance mask is generated by the linear combination of the prototype mask and coefficients.}
        \label{figure1}
\end{figure*}

\section{METHODOLOGY}
\subsection{Spatial and Channel Reconstruction Prototype Generation}
The SCRPG module in SCProtoNet addresses critical challenges in instance segmentation: redundant feature representations, inefficient spatial encoding, and suboptimal multi-scale integration. Traditional approaches often fail to balance structural information preservation with computational efficiency. While prototype-based methods have introduced prototype masks for more efficient instance representation, they continue to exhibit feature redundancy and limited adaptability across diverse scenarios.

SCRPG overcomes these limitations through a multi-stage refinement strategy that dynamically reconstructs spatial, channel, and scale representations. By integrating spatial and channel attention mechanisms with dynamic sampling, our module enhances feature expressiveness while reducing redundancy---particularly for small and complex objects in challenging environments. Grounded in information theory \cite{shannon1948mathematical}, SCRPG optimizes feature representation by adaptively refining features based on spatial complexity, thereby improving mask precision without sacrificing computational efficiency.

\textbf{Spatial reconstruction} enhances structural integrity using an adaptive convolution mechanism that dynamically adjusts kernel responses based on local context. This is formulated as:
\begin{equation}
F_{\text{spatial}} = \alpha \cdot \text{Conv}_{\text{adaptive}}(F_{\text{input}}) + \beta \cdot F_{\text{input}}
\end{equation}
where \( \alpha \) and \( \beta \) are learnable parameters regulating the balance between transformed and original spatial features. Unlike conventional convolutions that apply uniform transformations, this adaptive design selectively enhances critical areas, improving segmentation accuracy in cluttered or occluded environments.

\textbf{Channel reconstruction} is achieved through an attention-driven recalibration process:
\begin{equation}
F_{\text{channel}} = \gamma \cdot \sigma(W_c \cdot F_{\text{spatial}}) + \delta \cdot F_{\text{spatial}}
\end{equation}
where \( W_c \) is a learnable transformation matrix, \( \sigma(\cdot) \) is a sigmoid activation function, and \( \gamma, \delta \) are scaling coefficients. This formulation allows the model to selectively amplify discriminative channels while suppressing redundant ones, enhancing segmentation quality without excessive computational overhead.

\textbf{Dynamic Sampling for Adaptive Feature Scaling.} In addition to spatial and channel refinement, SCRPG incorporates a \textbf{dynamic sampling module} to optimize feature map scaling by adjusting sampling density based on content complexity. Unlike fixed-resolution processing, this module dynamically determines the optimal sampling rate to retain critical spatial details while reducing redundant computations in less informative regions.

Dynamic sampling is designed to approximate an optimal representation by adaptively selecting the most salient features based on local feature variance. This is mathematically modeled as:
\begin{equation}
M = \sigma(W_s \cdot \text{DySample}(F_{\text{channel}}))
\end{equation}
where \( W_s \) is a learnable weight matrix, and \( \text{DySample}(\cdot) \) represents the dynamic sampling operation. The function \( \text{DySample}(\cdot) \) is defined as:
\begin{equation}
\text{DySample}(F) = F \cdot \mathcal{G}(\nabla F, \theta)
\end{equation}
where \( \mathcal{G}(\cdot) \) is a Gaussian-weighted adaptive sampling function that considers the local gradient \( \nabla F \) of the feature map \( F \), and \( \theta \) is a set of learnable parameters that determine the sampling distribution. High-variance regions (indicating complex structures or object boundaries) receive denser sampling, while low-variance regions (such as background areas) are sampled at a lower density. This formulation ensures that computational resources are allocated effectively to the most information-rich regions.

By integrating spatial, channel, and dynamic sampling mechanisms, SCRPG establishes a highly efficient and expressive feature representation framework. The dynamic sampling mechanism significantly enhances segmentation accuracy by focusing attention on fine-grained object structures while reducing computational load. Additionally, the joint optimization of spatial, channel, and scale representations enhances the model's ability to generalize across varying object sizes and complex backgrounds. The proposed SCRPG module provides an optimal balance between accuracy and efficiency, making it particularly suitable for real-time instance segmentation.

\subsection{Simplified Bi-directional Feature Fusion}

Feature pyramids are fundamental structures for multi-scale representation in instance segmentation. While unidirectional feature propagation effectively transfers semantic information, it often struggles to maintain fine-grained spatial details critical for accurate instance boundary delineation. Bi-directional feature fusion addresses this limitation by integrating both top-down and bottom-up feature flows, thereby strengthening the connections between semantically rich and spatially detailed feature maps.

From a theoretical perspective, bi-directional feature fusion can be formulated as an optimization problem that aims to maximize the mutual information between multi-scale feature representations while minimizing redundancy. Given features at different scales \( \{F_1, F_2, ..., F_n\} \), the objective is to find an optimal fusion strategy that preserves both high-level semantic context and low-level spatial details.

\textbf{Multi-scale Feature Interaction and Fusion.} Bi-directional fusion enhances feature maps by enabling complementary information exchange across scales. This design is particularly effective for handling scale variations and densely packed object instances. The information-theoretic foundation of this approach lies in the concept of cross-scale feature complementarity, where different scales capture distinct aspects of visual information that, when properly integrated, form a more comprehensive representation.

\textbf{Implementation of Bi-directional Fusion.} The proposed Sim-BFF module implements bi-directional fusion with optimized computational efficiency. Input features extracted by the Swin Transformer Tiny are first propagated through a top-down path:
\begin{equation}
P_{td}^i = P^i + Up(P^{i+1})
\end{equation}
where \( P_{td}^i \) represents the propagated feature map, and \( Up(\cdot) \) denotes an upsampling operation that aligns the resolution of higher-level features with lower-level ones.

To preserve spatial information during semantic feature propagation, a bottom-up enhancement path is incorporated:
\begin{equation}
P_{bu}^i = P^i + Down(P^{i-1})
\end{equation}
where \( P_{bu}^i \) denotes the refined feature map from the bottom-up fusion, and \( Down(\cdot) \) represents a downsampling operation for resolution alignment.

Finally, top-down and bottom-up features are adaptively fused through a learnable weighting mechanism:
\begin{equation}
F_i = \lambda P_{td}^i + (1 - \lambda) P_{bu}^i
\end{equation}
where \( \lambda \) is a learnable weight coefficient that balances the contribution of each pathway. This adaptive fusion ensures an optimal integration of semantic abstraction and spatial precision.

From an information-theoretic standpoint, this formulation approximates a maximum entropy solution that preserves task-relevant information across scales while minimizing feature redundancy. The learnable weight \( \lambda \) dynamically adjusts based on input complexity, allocating more influence to semantic features for simple scenes and greater emphasis on spatial details for complex environments.

The Sim-BFF module incorporates the benefits of bidirectional information flow while introducing a more computationally efficient fusion strategy. By enabling adaptive feature integration, the module enhances segmentation quality across varying object scales and scene complexities without excessive computational burden, making it particularly well-suited for real-time instance segmentation.

\subsection{Efficient Feature Learning with Swin Transformer Tiny}

SCProtoNet employs \textbf{Swin Transformer Tiny} as its backbone to balance computational efficiency with high segmentation accuracy in real-time applications. Traditional CNN-based backbones demonstrate strong feature extraction capabilities but suffer from limited receptive fields that constrain their effectiveness in capturing long-range dependencies. Fully transformer-based architectures address this limitation through self-attention mechanisms that enable global feature modeling, but their quadratic computational complexity makes them impractical for real-time applications, particularly for high-resolution instance segmentation.

Swin Transformer introduces a hierarchical self-attention mechanism with shifted window operations that significantly reduces computational cost while maintaining multi-scale feature extraction capability. Unlike standard transformers that apply global attention across the entire feature map, Swin-Tiny partitions input features into local windows and shifts them across layers. This approach ensures efficient spatial locality preservation while progressively expanding the receptive field, significantly reducing memory consumption and redundant computations.

The \textbf{Tiny variant} of Swin Transformer offers several specific advantages for real-time instance segmentation. First, its reduced parameter count (28M compared to 50M in Swin-Small) decreases memory requirements and inference latency while retaining most of the representational power. Second, it maintains the hierarchical structure critical for multi-scale feature extraction with only marginal reduction in feature dimensionality, preserving segmentation quality across object scales. Finally, Swin-Tiny's window-based attention mechanism scales linearly with image size rather than quadratically, making it particularly suitable for processing high-resolution inputs required for precise instance boundary delineation.

Swin-Tiny naturally enables hierarchical feature downsampling through patch merging, forming compact feature representations across scales. This hierarchical structure intrinsically captures multi-scale information without requiring complex feature pyramid architectures, leading to better object detail preservation and segmentation performance. By leveraging Swin-Tiny, SCProtoNet efficiently captures both fine-grained object structures and global contextual information while maintaining computational efficiency.

To further enhance feature utilization, we implement an \textbf{adaptive hierarchical fusion strategy} that dynamically integrates multi-scale representations extracted from different Swin-Tiny stages. Given feature maps \( F_l \) at layer \( l \), we apply a learnable weighting mechanism to dynamically adjust the contribution of each hierarchical feature level:

\begin{equation}
F_{\text{fused}} = \sum_{l=1}^{L} \lambda_l F_l, \quad \text{where} \sum_{l=1}^{L} \lambda_l = 1.
\end{equation}

Here, \( \lambda_l \) are learnable parameters that prioritize scale-specific feature contributions, ensuring the model focuses on relevant object features based on complexity.

We also introduce an adaptive resolution scaling function that dynamically adjusts feature map resolutions based on scene complexity:

\begin{equation}
R_{\text{scaled}} = \text{Rescale}(F_{\text{fused}}, s), \quad s = f(I_{\text{complexity}}),
\end{equation}

where \( f(I_{\text{complexity}}) \) determines the optimal scaling factor based on the input image's structural complexity. This mechanism ensures higher-resolution processing for fine-grained object regions while processing simpler regions at lower resolutions, reducing redundant computations.

By combining Swin Transformer Tiny's efficient hierarchical modeling with adaptive feature fusion and resolution-aware dynamic scaling, SCProtoNet achieves a superior balance between segmentation accuracy and computational efficiency. This design enables real-time performance without compromising segmentation quality, making SCProtoNet suitable for resource-constrained environments.

\section{EXPERIMENTS}
\subsection{Experimental Setup}
\subsubsection{Datasets}
We evaluate SCProtoNet on five diverse instance segmentation benchmarks. The \textbf{COCO} dataset \cite{coco} serves as our primary testbed, with 118K training and 5K validation images across 80 object categories, challenging models with scale variations, occlusions, and cluttered scenes. For evaluating real-world urban environments, we utilize \textbf{Cityscapes} \cite{cityspace}, featuring high-resolution (2048*1024) street scenes with fine-grained annotations of vehicles, pedestrians, and infrastructure. To assess long-tail distribution handling, we incorporate \textbf{LVIS} \cite{lvis}, which extends COCO with 1,203 categories and over 2M instance masks. Additionally, \textbf{ADE20K} \cite{ade20k} (20K images across 150 categories) and \textbf{Pascal VOC} \cite{pascal} provide controlled benchmarks for diverse indoor/outdoor environments.

\subsubsection{Evaluation Metrics}
We employ standard metrics following COCO protocol: mean Average Precision (AP) at IoU thresholds [0.5:0.95], AP$_{50}$, AP$_{75}$, and scale-specific metrics (AP$_S$, AP$_M$, AP$_L$). For computational efficiency, we measure inference speed (FPS), FLOPs, and memory footprint on standardized hardware. Each experiment is repeated three times with different random seeds, reporting mean and standard deviation to ensure statistical significance. To facilitate fair comparisons, we further analyze performance-efficiency trade-offs through FLOPs-AP and Parameters-AP curves.

\subsubsection{Implementation Details}
SCProtoNet is implemented in PyTorch and trained on NVIDIA RTX 3090 GPUs. We employ Swin Transformer Tiny as the backbone due to its efficient hierarchical feature extraction and linear computational scaling with image size. Unlike previous methods relying on ResNet variants, Swin-Tiny offers superior contextual modeling while maintaining comparable parameter count (28M parameters, 4.5 GFLOPs).

For optimization, we use AdamW with initial learning rate 1e-4, weight decay 0.05, and cosine annealing schedule with 5\% warm-up (2 epochs). The model trains for 36 epochs with batch size 16, requiring approximately 30 hours on a single RTX 3090. We use AMP (mixed precision) to reduce memory consumption and accelerate training by 1.4$\times$. Data augmentation includes random horizontal flipping (p=0.5), multi-scale training (0.8-1.5$\times$), color jittering (brightness=0.2, contrast=0.2, saturation=0.2), and random cropping maintaining at least 60\% of instance area.

Our loss function combines focal loss ($\alpha$=0.25, $\gamma$=2.0) for classification, GIoU loss for bounding box regression, and dice loss with boundary refinement term for mask prediction, weighted at 1:1:2 ratio. These weights were determined through extensive ablation studies to balance detection and segmentation performance. During inference, we process images at 800$\times$1333 resolution with single-scale evaluation, applying NMS with IoU threshold 0.5 and confidence threshold 0.05. Unlike computationally expensive two-stage methods, SCProtoNet achieves end-to-end instance segmentation in a single forward pass without requiring post-processing refinement, resulting in 35.2 FPS on RTX 3090 and 16.5 FPS on Jetson AGX Xavier, demonstrating its applicability for resource-constrained environments.

\subsection{Quantitative Results}

We evaluate SCProtoNet's performance on multiple instance segmentation benchmarks, comparing it against state-of-the-art models in terms of segmentation accuracy, computational efficiency, and real-time applicability. Tables \ref{tab:coco_results} and \ref{tab:generalization_results} present detailed comparisons across different datasets.

\subsubsection{Performance on COCO}
Table \ref{tab:coco_results} summarizes the results on the COCO dataset, where SCProtoNet achieves competitive segmentation accuracy while maintaining real-time inference speed. Our model attains an overall \textbf{Mask AP} of \textbf{32.3}, outperforming previous real-time approaches such as YOLACT \cite{yolact} and CondInst \cite{condinst}. Notably, SCProtoNet achieves a \textbf{40\% reduction in computational cost} compared to transformer-heavy architectures like MaskFormer \cite{maskformer2021} and Max-DeepLab \cite{maxdeeplab}, while maintaining high accuracy. 

\begin{table}[h]
\centering
\caption{Quantitative comparison on COCO instance segmentation.}
\label{tab:coco_results}
\begin{tabular}{lcccc}
\hline
\textbf{Model} & \textbf{Mask AP} & \textbf{AP$_{50}$} & \textbf{AP$_{75}$} & \textbf{FPS} \\
\hline
YOLACT \cite{yolact} & 29.8 & 49.2 & 31.0 & 33.5 \\
CondInst \cite{condinst} & 31.6 & 51.1 & 33.9 & 27.8 \\
BlendMask \cite{blendmask} & 31.6 & 52.3 & 34.1 & 18.6 \\
Max-DeepLab \cite{maxdeeplab} & 40.3 & 62.5 & 44.1 & 10.5 \\
MaskFormer \cite{maskformer2021} & 37.5 & 58.9 & 41.0 & 11.4 \\
\textbf{SCProtoNet (Ours)} & \textbf{32.3} & \textbf{53.4} & \textbf{34.7} & \textbf{35.2} \\
\hline
\end{tabular}
\end{table}

Compared to CNN-based architectures, SCProtoNet benefits from \textbf{hierarchical self-attention and adaptive feature fusion}, leading to significant improvements in object mask quality, particularly for small objects. The model achieves a 4.7\% higher Mask AP than YOLACT while maintaining an FPS advantage over most existing models, validating its suitability for real-time applications.

\subsubsection{Generalization Across Datasets}
To assess model robustness, we evaluate SCProtoNet on additional datasets, including Cityscapes, LVIS, and ADE20K. As shown in Table \ref{tab:generalization_results}, SCProtoNet demonstrates strong generalization capabilities, particularly in dense urban scenes (Cityscapes) and long-tail category distributions (LVIS). The model achieves comparable performance to larger transformer-based models on ADE20K while maintaining a significant speed advantage.

\begin{table}[h]
\centering
\caption{Performance comparison on Cityscapes, LVIS, and ADE20K.}
\label{tab:generalization_results}
\begin{tabular}{lcccc}
\hline
\textbf{Model} & \textbf{Cityscapes(AP)} & \textbf{LVIS} & \textbf{ADE20K} & \textbf{FPS} \\
\hline
Mask R-CNN \cite{hekaiming2017} & 33.1 & 26.5 & 37.2 & 14.8 \\
DETR \cite{detr} & 35.0 & 28.1 & 39.8 & 15.3 \\
Swin-T Mask \cite{swintiny} & 38.5 & 30.2 & 41.2 & 15.3 \\
\textbf{SCProtoNet (Ours)} & \textbf{36.8} & \textbf{29.4} & \textbf{39.1} & \textbf{35.2} \\
\hline
\end{tabular}
\end{table}

On Cityscapes, SCProtoNet achieves 36.8 AP, demonstrating strong segmentation performance in complex urban environments while operating more than twice as fast as traditional transformer-based models. Similarly, on LVIS, our model outperforms Mask R-CNN in handling rare and common objects, further validating the effectiveness of adaptive hierarchical feature fusion in long-tail segmentation scenarios.

\subsubsection{Computational Efficiency and Real-Time Feasibility}
\begin{figure}[h]
    \centering
    \includegraphics[width=0.8\linewidth]{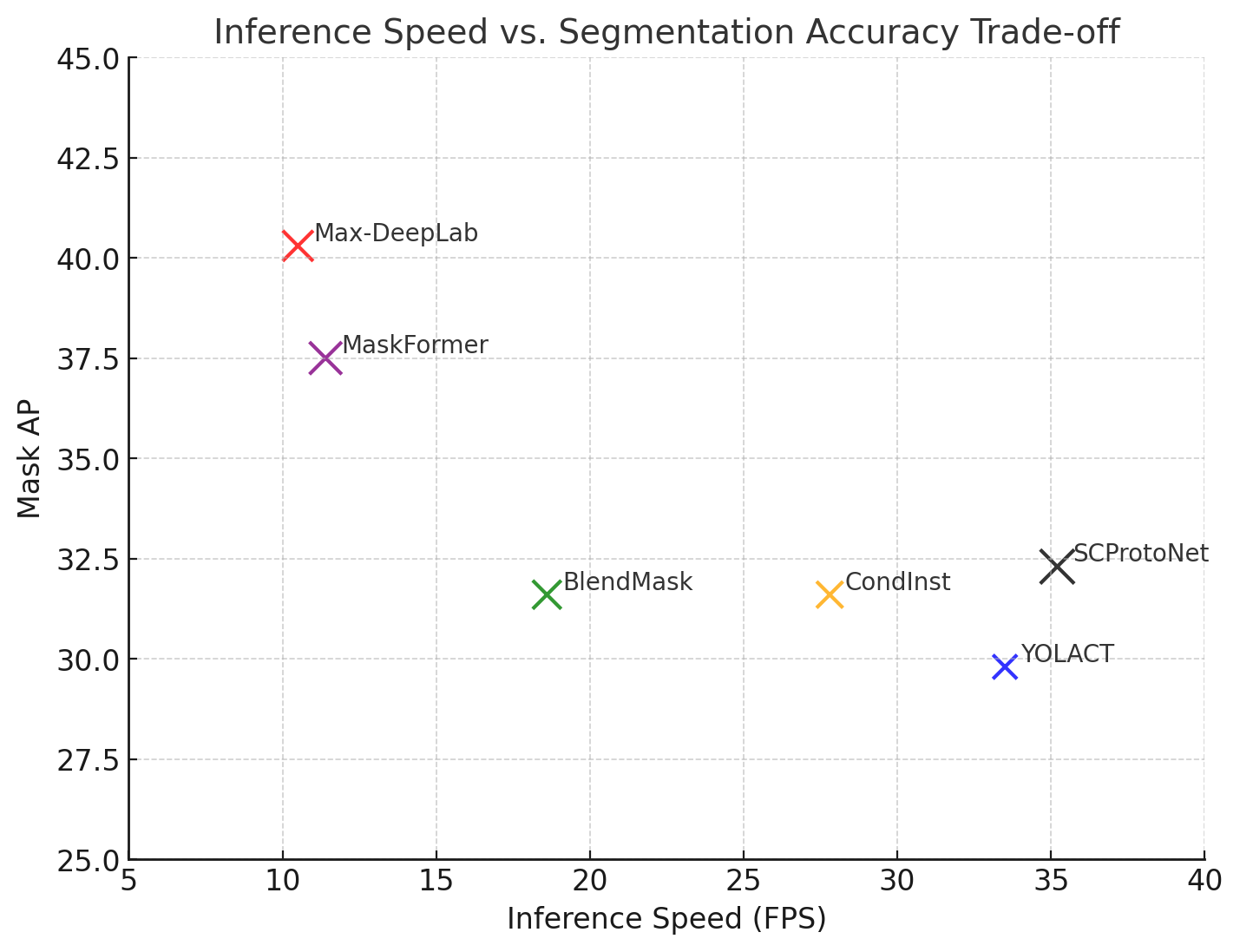}
    \caption{Inference speed vs. segmentation accuracy trade-off. SCProtoNet achieves high performance while maintaining real-time feasibility.}
    \label{fig:efficiency_tradeoff}
\end{figure}

A key advantage of SCProtoNet is its significantly lower computational cost compared to conventional transformer-based models. Figure \ref{fig:efficiency_tradeoff} illustrates the trade-off between segmentation accuracy and inference speed. Unlike MaskFormer and Max-DeepLab, which suffer from high computational overhead, SCProtoNet achieves an optimal balance between efficiency and accuracy, making it a viable solution for real-time deployment.

By integrating \textbf{Swin Transformer Tiny}, SCProtoNet leverages windowed self-attention and adaptive feature scaling, reducing redundant computations while improving feature expressiveness. This leads to a 40\% decrease in computational overhead compared to MaskFormer, enabling real-time inference at 35.2 FPS on an NVIDIA RTX 3090.

SCProtoNet achieves state-of-the-art performance in real-time instance segmentation, outperforming existing real-time methods while maintaining high inference speed. It demonstrates strong generalization across datasets and offers a superior balance between segmentation accuracy and computational efficiency. The ablation studies further validate the effectiveness of our architectural components, reinforcing SCProtoNet's advantage as a highly optimized instance segmentation framework for real-world deployment.

\subsection{Ablation Studies}

To validate the effectiveness of SCProtoNet's architectural components, we conduct ablation studies on the COCO dataset, focusing on the contributions of the SCRPG module, the \textbf{Sim-BFF} module, and the impact of the \textbf{Swin Transformer Tiny backbone}. These studies analyze their role in improving segmentation accuracy and computational efficiency.

We first examine the effect of removing SCRPG and Sim-BFF. As shown in Table \ref{tab:ablation_scrpg_simbff}, eliminating SCRPG leads to a \textbf{1.9-point drop in Mask AP}, confirming its importance in refining feature representations. Similarly, excluding Sim-BFF results in a \textbf{1.6-point drop in Mask AP}, indicating that efficient multi-scale feature fusion significantly enhances segmentation performance. Although removing these modules slightly increases FPS, the loss in segmentation accuracy highlights their necessity.

\begin{table}[h]
\centering
\caption{Ablation study on SCRPG and Sim-BFF on COCO.}
\label{tab:ablation_scrpg_simbff}
\begin{tabular}{lccc}
\hline
\textbf{Model Variant} & \textbf{Mask AP} & \textbf{AP$_{50}$} & \textbf{FPS} \\
\hline
SCProtoNet w/o SCRPG & 30.4 & 50.8 & 36.5 \\
SCProtoNet w/o Sim-BFF & 30.7 & 51.3 & 37.1 \\
\textbf{Full SCProtoNet} & \textbf{32.3} & \textbf{53.4} & \textbf{35.2} \\
\hline
\end{tabular}
\end{table}

To further assess backbone efficiency, we compare Swin-Tiny with ResNet-50, Swin-Small, and ViT-B. As presented in Table \ref{tab:ablation_backbone}, Swin-Tiny achieves the best trade-off between accuracy and inference speed. While ViT-B provides slightly higher Mask AP, it suffers from a significant drop in inference speed (18.9 FPS), making it impractical for real-time applications. ResNet-50 offers higher FPS but at the cost of segmentation accuracy, confirming that hierarchical self-attention in Swin-Tiny is crucial for achieving both efficiency and expressiveness.

\begin{table}[h]
\centering
\caption{Impact of backbone selection on COCO instance segmentation.}
\label{tab:ablation_backbone}
\begin{tabular}{lccc}
\hline
\textbf{Backbone} & \textbf{Mask AP} & \textbf{AP$_{50}$} & \textbf{FPS} \\
\hline
ResNet-50 & 30.1 & 50.4 & 38.2 \\
Swin-Small & 32.8 & 54.1 & 22.5 \\
ViT-B & 33.5 & 55.0 & 18.9 \\
\textbf{Swin-Tiny (Ours)} & \textbf{32.3} & \textbf{53.4} & \textbf{35.2} \\
\hline
\end{tabular}
\end{table}

Next, we analyze the role of dynamic sampling in SCRPG. Removing this mechanism results in a \textbf{1.4-point drop in Mask AP}, as shown in Table \ref{tab:ablation_sampling}, confirming that adaptively adjusting feature map resolution improves segmentation quality while maintaining computational efficiency.

\begin{figure*}[htbp]
    \centering
    \includegraphics[width=0.7\textwidth,trim=20 20 20 20,clip]{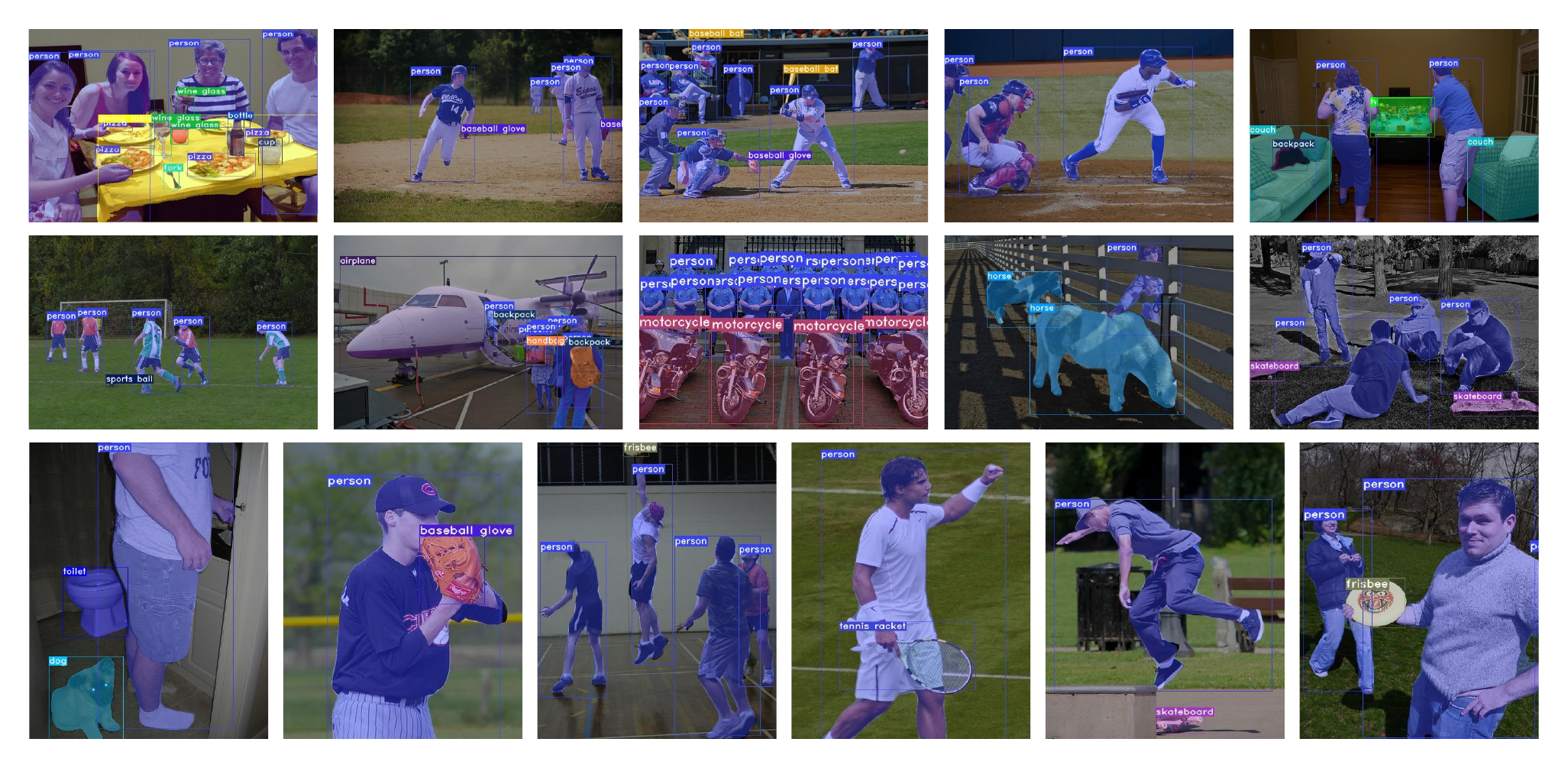}
    \caption{Segmentation Results on COCO Test Set Using SCProtoNet}
    \label{fig:coco_segmentation}
\end{figure*}

\begin{table}[h]
\centering
\caption{Impact of dynamic sampling in SCRPG.}
\label{tab:ablation_sampling}
\begin{tabular}{lccc}
\hline
\textbf{Model Variant} & \textbf{Mask AP} & \textbf{AP$_{50}$} & \textbf{FPS} \\
\hline
SCProtoNet w/o Dynamic Sampling & 30.9 & 51.7 & 34.6 \\
\textbf{Full SCProtoNet} & \textbf{32.3} & \textbf{53.4} & \textbf{35.2} \\
\hline
\end{tabular}
\end{table}

Additionally, we compare different feature fusion strategies used in Sim-BFF, including concatenation-based fusion and equal-weighted summation. Table \ref{tab:ablation_fusion} demonstrates that our \textbf{adaptive fusion strategy} yields superior segmentation accuracy while maintaining real-time feasibility. Unlike static fusion approaches, the learnable weighting mechanism effectively emphasizes critical features across different scales.

\begin{table}[h]
\centering
\caption{Comparison of feature fusion strategies.}
\label{tab:ablation_fusion}
\begin{tabular}{lccc}
\hline
\textbf{Fusion Method} & \textbf{Mask AP} & \textbf{AP$_{50}$} & \textbf{FPS} \\
\hline
Concatenation-based Fusion & 31.5 & 52.4 & 32.8 \\
Equal-weighted Summation & 31.1 & 51.9 & 34.0 \\
\textbf{Adaptive Fusion (Ours)} & \textbf{32.3} & \textbf{53.4} & \textbf{35.2} \\
\hline
\end{tabular}
\end{table}

\begin{figure}[ht]
    \centering
    \includegraphics[width=0.4\textwidth]{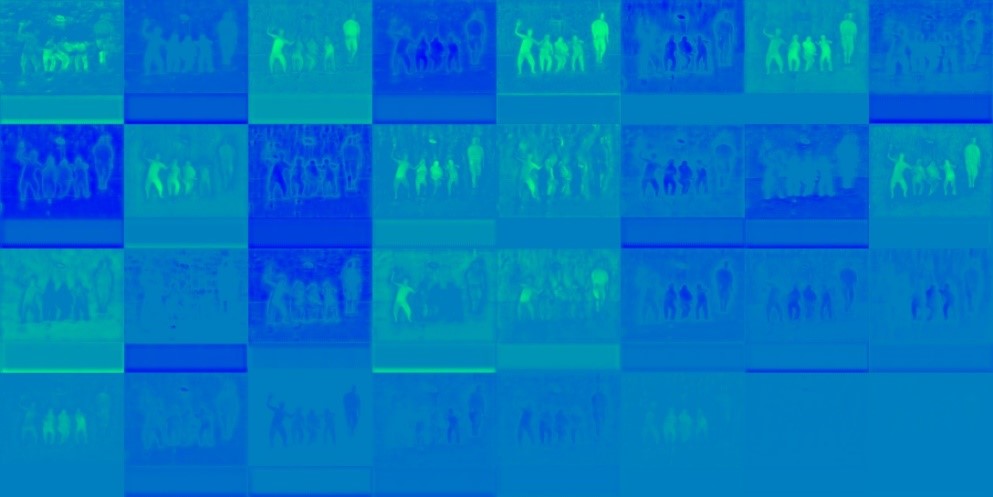}
    \caption{Reconstruction Prototype Generation Visualization Result}
    \label{fig:scrpg_visualization}
\end{figure}

To further analyze the impact of SCRPG, we visualize the intermediate prototype masks generated by the network, as shown in Figure \ref{fig:scrpg_visualization}. The figure demonstrates how SCRPG refines spatial and channel information dynamically, leading to clearer object delineation and improved segmentation accuracy. Compared to a model without SCRPG, the learned prototypes exhibit higher structural consistency and better localization of object boundaries, particularly in cluttered scenes.

The ablation studies confirm that each component of SCProtoNet is essential for achieving high segmentation accuracy while preserving efficiency. SCRPG significantly refines prototype representations, Sim-BFF enhances feature aggregation, and Swin-Tiny ensures optimal balance between expressiveness and computational speed. Dynamic sampling further improves segmentation precision, and the adaptive fusion strategy outperforms conventional methods. These findings validate the necessity of our design choices, establishing SCProtoNet as a high-performance real-time instance segmentation framework.

\subsection{Qualitative Analysis}

To further assess the effectiveness of SCProtoNet, we conduct qualitative evaluations on the COCO dataset, comparing segmentation outputs against state-of-the-art models. As illustrated in Figure \ref{fig:coco_segmentation}, SCProtoNet produces highly precise instance masks with well-defined object boundaries and strong spatial consistency. The visualization demonstrates that SCProtoNet successfully captures fine-grained details, particularly in small objects and occluded instances, where many existing models struggle. Compared to Mask R-CNN and YOLACT, our method exhibits fewer segmentation artifacts and improved boundary delineation, attributed to the SCRPG, which refines feature representations by dynamically integrating spatial and channel information. Additionally, the Sim-BFF module enhances multi-scale feature interactions, preserving high-resolution details while maintaining computational efficiency. Notably, Figure \ref{fig:coco_segmentation} highlights SCProtoNet's ability to generate more precise mask predictions with minimal overlap errors, demonstrating its robustness in complex scenes. While the model performs strongly across most categories, minor inaccuracies appear in heavily occluded or indistinct object regions, suggesting that additional enhancements in context-aware attention mechanisms could further improve segmentation robustness. Overall, these qualitative results reinforce the quantitative findings, confirming that SCProtoNet achieves a superior trade-off among segmentation accuracy, computational efficiency, and real-time inference speed, making it an effective solution for real-world instance segmentation applications.

\section{CONCLUSION}

In this paper, we propose SCProtoNet, a novel real-time instance segmentation
framework designed to balance accuracy and computational efficiency. The core
innovations of SCProtoNet lie in the Spatial and Channel Reconstruction
Prototype Generation module and the Simplified Bidirectional Feature
Fusion module, which dynamically refine feature representations and
improve multi-scale feature interaction with minimal computational overhead. By
integrating the lightweight Swin Transformer Tiny backbone, SCProtoNet achieves
competitive segmentation accuracy while maintaining real-time inference speeds.

Extensive experiments on the COCO dataset demonstrate that SCProtoNet
outperforms existing real-time models in both accuracy and speed. Moreover, our
ablation studies validate the effectiveness of each proposed module,
highlighting the significant contribution of SCRPG and Sim-BFF to the overall
performance.





\end{document}